\documentclass[10pt,twocolumn,letterpaper]{article}

\usepackage[letterpaper,top=20mm,bottom=19mm,left=15.5mm,right=15.5mm,columnsep=6.4mm,headheight=19pt,headsep=6mm]{geometry}
\usepackage{mathptmx}
\usepackage[T1]{fontenc}
\usepackage{microtype}
\usepackage{amsmath,amssymb,amsthm}
\usepackage{mathtools}
\usepackage{graphicx}
\usepackage{booktabs}
\usepackage{tabularx}
\newcolumntype{Y}{>{\centering\arraybackslash}X}
\usepackage[table]{xcolor}
\usepackage{caption}
\usepackage{fancyhdr}
\usepackage{hyperref}

\definecolor{iccvblue}{RGB}{24,58,108}
\definecolor{physteal}{RGB}{15,118,110}
\definecolor{phystint}{RGB}{237,248,247}
\definecolor{headergray}{RGB}{130,142,158}
\definecolor{rulegray}{RGB}{203,213,225}

\hypersetup{
  colorlinks=true,
  linkcolor=iccvblue,
  citecolor=iccvblue,
  urlcolor=iccvblue
}

\renewcommand{\headrulewidth}{0.4pt}
\renewcommand{\headrule}{\hbox to\headwidth{\color{rulegray}\leaders\hrule height \headrulewidth\hfill}}

\newcommand{\R}{\mathbb{R}}
\newcommand{\norm}[1]{\left\|#1\right\|_2}

\title{\vspace{-8mm}\textbf{\Large TanField: Local Geometric Reference Fields\\for Training-Free 3D Anomaly Detection}}
\author{
  \textbf{Ning Zhu}\\
  Xi'an University of Technology\\
  {\tt\small ningzhu896@gmail.com}
}
\date{}

\begin{document}
\maketitle
\thispagestyle{plain}

\begin{abstract}
Detecting subtle 3D surface defects requires distinguishing geometric deviations from variations in sampling, visibility, and normal shape. We present \textbf{TanField}, a training-free 3D anomaly detector that operates directly on normal reference scans, without neural networks, external pretraining, or synthetic anomaly supervision. Given an aligned query and reference, TanField measures local geometric deviations through spatial displacement, tangent-plane deflection, and surface-normal tilt, with scales estimated from the observed geometry. A geometry-derived boundary confidence reduces unreliable normal responses near open scan boundaries. To accommodate normal shape variation, TanField evaluates reference templates independently and combines their anomaly fields through a pointwise minimum. Robust score calibration and multi-scale neighborhood aggregation yield point-level and object-level anomaly scores. Using four normal references per category, TanField achieves object-level and point-level AUROC of 91.60\% and 97.20\% on Real3D-AD, and 94.05\% and 98.42\% on Anomaly-ShapeNet, respectively. These results demonstrate the effectiveness of explicit surface geometry for rigid 3D anomaly detection.
\end{abstract}

\section{Introduction}
\label{sec:intro}

Three-dimensional industrial anomaly detection aims to identify geometric defects such as dents, bulges, cracks, and missing material from point clouds~\cite{liu2023real3dad,li2024shapenet}. Learning-based methods have made substantial progress through feature reconstruction, neural implicit fields, and synthetic defect supervision~\cite{zhou2024r3dad,ye2025po3ad,li2025pasdf,wu2026aard,grim2026}. Their effectiveness, however, can come with category-specific training or dependence on learned representations. For rigid objects with a small set of normal reference scans, we investigate a complementary approach: detecting surface defects directly from the observed geometry, without neural networks or training.

Reference-based inspection starts from a simple observation: a geometric defect changes the local surface relative to a normal reference. Classical descriptors and registration-based detectors~\cite{liu2023real3dad,horwitz2023btf,template3dad2025} provide useful tools for establishing correspondence. Yet alignment alone is not sufficient for reliable inspection. The remaining differences between two scans reflect both actual defects and benign variations in sampling, visibility, and object shape. The central challenge is to distinguish these sources of geometric deviation.

First, a nearest-neighbor distance measures spatial separation but does not describe how a local surface changes. Sampling differences can produce nonzero distances even on an undamaged surface. Conversely, a shallow defect can alter the surface orientation while producing only a small spatial offset. The distance to a reference tangent plane and the discrepancy between local normals offer complementary information. Combining these quantities requires accounting for their different units and for the intrinsic variability of normal geometry.

Second, partial scans introduce open boundaries and incomplete visibility. Along a scan boundary, the neighborhood used for normal estimation is asymmetric, making the estimated orientation more sensitive to noise. Such responses can dominate an object-level maximum even when the rest of the surface is well aligned. A confidence measure derived from local sampling geometry can attenuate unreliable responses without requiring a learned segmentation model.

Third, several normal reference scans may capture different valid shapes. Fusing them into one cloud can create overlapping surfaces when the instances or their alignments differ. Independent reference comparisons instead allow local structures to be explained by different normal instances while retaining the geometry of each template. This motivates a scoring rule that combines reference energies rather than reference points.

\begin{figure*}[!t]
  \centering
  \includegraphics[width=0.92\textwidth]{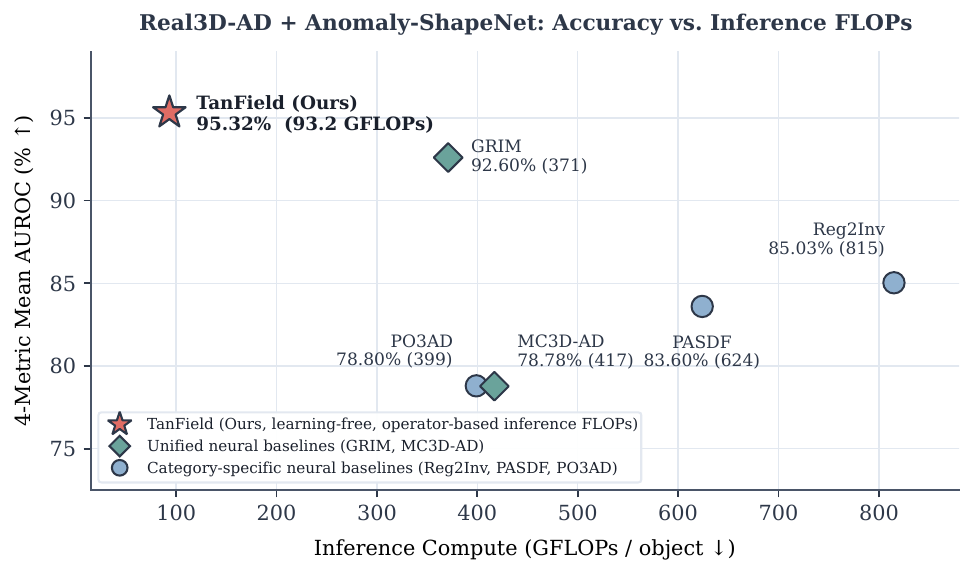}
  \caption{Four-metric mean AUROC---averaged over Real3D-AD and Anomaly-ShapeNet object- and point-level AUROCs---versus inference compute (GFLOPs/object). TanField requires 93.2 GFLOPs (equal-weight operator-based mean across Real3D-AD 100.0 and Anomaly-ShapeNet 86.5, including full-resolution upsampling) with zero training and zero learnable parameters, reaching 95.32\% mean AUROC. Baseline FLOPs follow GRIM~\cite{grim2026}, Table 7 (units omitted in source, interpreted as GFLOPs).}
  \label{fig:sota}
\end{figure*}

\begin{figure*}[!t]
  \centering
  \includegraphics[width=\textwidth]{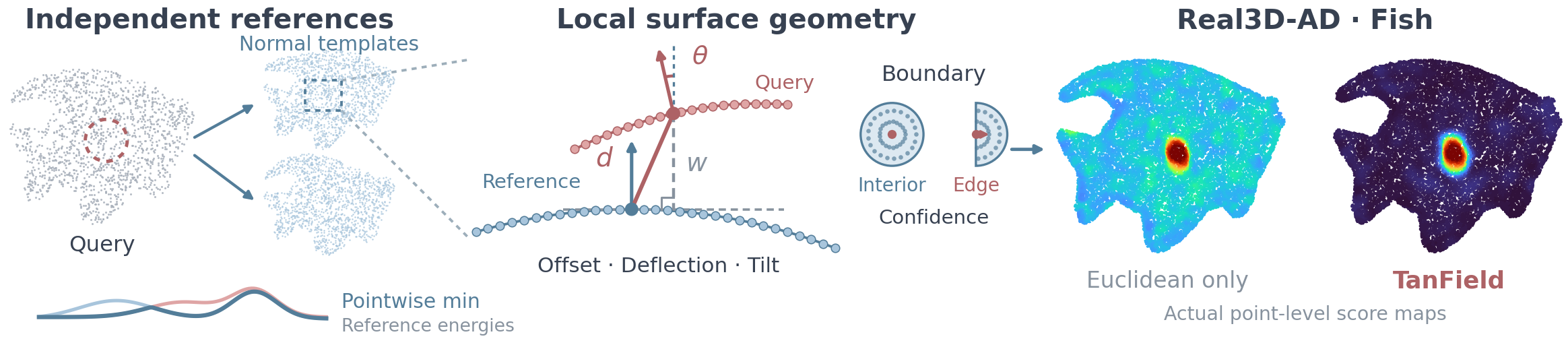}
  \caption{Overview of TanField. Queries are aligned to separate normal references. A local surface detail illustrates displacement, tangent-plane deflection and normal tilt; boundary confidence downweights unreliable open edges. The pointwise minimum of reference energies is calibrated and aggregated. The right shows actual Fish score maps (Fig.~\ref{fig:qual}); other elements are schematic.}
  \label{fig:overview}
\end{figure*}

We present \textbf{TanField}, a training-free framework for rigid 3D anomaly detection (Fig.~\ref{fig:overview}). It aligns the query independently to normal templates using multi-hypothesis registration. A local geometric reference field then combines spatial displacement, tangent-plane deflection, and surface-normal tilt, with spatial and angular scales estimated from the reference and query geometry. A boundary confidence derived from the centroid offset of an ideal half-disk reduces the influence of unreliable normal estimates near open scan boundaries.

Rather than merging templates, TanField takes the pointwise minimum of the energy fields associated with valid aligned references. Robust per-object score calibration and multi-scale neighborhood aggregation yield the final anomaly map and object score. All stages operate on point coordinates and estimated normals, without external pretraining or synthetic anomaly supervision.

With four normal references per category, TanField achieves 91.60\% object-level and 97.20\% point-level AUROC on Real3D-AD, and 94.05\% and 98.42\% on Anomaly-ShapeNet (Fig.~\ref{fig:sota}). These results show that explicit local geometry can provide competitive detection and localization in the studied rigid-object settings. We further examine the contribution of the geometric terms, reference count, and robustness to pose, noise, and sampling density.

Our contributions are threefold:
\begin{enumerate}\setlength{\itemsep}{1pt}\setlength{\parskip}{0pt}
  \item A local geometric reference field combining displacement, tangent-plane deflection, and intrinsically scaled normal tilt for training-free surface defect detection.
  \item Geometry-derived boundary confidence and independent multi-template scoring to address unreliable boundary responses and normal shape variation.
  \item A neural-network-free detection framework evaluated on two point-cloud benchmarks, with component ablations, reference-count analysis, and robustness tests.
\end{enumerate}

\section{Related Work}
\label{sec:related}

\paragraph{Reference-based 3D anomaly detection.}
Classical descriptors remain useful for industrial inspection: BTF~\cite{horwitz2023btf} demonstrates the effectiveness of handcrafted 3D features. Reg3D-AD~\cite{liu2023real3dad} combines registration with a memory bank of local and global features. ISMP~\cite{ismp2025} augments feature matching with internal spatial information, while Template3D-AD~\cite{template3dad2025} matches center-point representations between a test scan and a normal template. These approaches establish the value of explicit geometric correspondence and reference-based comparison. TanField instead scores deviations directly in local surface geometry, without a learned feature extractor.

\paragraph{Learning-based 3D anomaly detection.}
IMRNet~\cite{li2024shapenet} learns to restore normal geometry from perturbed inputs, R3D-AD~\cite{zhou2024r3dad} uses diffusion-based reconstruction, and PO3AD~\cite{ye2025po3ad} learns point offsets from synthetic anomalies. PASDF~\cite{li2025pasdf} represents normal shape with a learned pose-aware signed distance field, while AARD~\cite{wu2026aard} combines geometric alignment with anomaly-aware reconstruction. GRIM~\cite{grim2026} learns relational defect cues from pseudo-anomalies. In contrast, TanField uses normal references and directly computed geometric quantities rather than optimizing a reconstruction or discrimination network.

\paragraph{Learning-free geometric scoring.}
FPFH~\cite{rusu2009fpfh} and fast global registration~\cite{zhou2016fgr} support geometric correspondence. TanField combines spatial displacement, tangent-plane deflection, and normal tilt with boundary confidence and independent reference energy fields. Our focus is surface-based scoring after registration.

\section{Method: TanField}
\label{sec:method}

Given $K$ normal reference point clouds $\{T_k\}_{k=1}^{K}$ ($K \le 4$) of a rigid object category and a test point cloud $Q \subset \R^3$ (either a single-view partial scan or a full 360-degree CAD cloud), TanField outputs a point-level anomaly field $S(\mathbf{p}_i)$ for every $\mathbf{p}_i \in Q$ and an object-level score $S_{\mathrm{obj}}(Q)$, using zero learnable parameters and zero training.

\subsection{Normal Reference Construction}
Each normal template is deterministically subsampled to at most 16,384 points, centered at its mean, and divided by the bounding-box diagonal of the first template. We retain the templates separately under this common scale.

We estimate unit normals on the GPU using the smallest eigenvector of the Gaussian-weighted covariance of each point's 32 nearest neighbors. We record the median 4-NN spacing $h_k$ and estimate the angular scale from the 95th percentile of the mean sine of normal angles over 8-NN neighborhoods, with a floor of 0.08:
\begin{equation}
  \sigma_{\theta,k} = \max\left(\mathrm{Quantile}_{0.95}\left\{\frac{1}{8}\sum_{m\in\mathcal{N}_8(j)} \sin\angle(\mathbf{n}_j^{T_k}, \mathbf{n}_m^{T_k})\right\},\; 0.08\right).
  \label{eq:sigma_theta}
\end{equation}
The angular term is the square root of one minus the squared inner product of unit normals, and is therefore sign-invariant. The two scales adapt to sampling density and local surface variation.

\subsection{Multi-Hypothesis Registration}
We align the query to each normal reference independently. Partial scans require particular care because their centroids may differ from those of full reference scans and their normal orientations may be ambiguous. We therefore generate several initial poses and refine them using trimmed registration on the GPU.

\paragraph{Feature matching.}
We voxel-downsample each cloud at $v = 0.032$, retaining at most 1,600 keypoints. Local PCA estimates normals, and 8-NN breadth-first traversal propagates consistent signs. Reference normals are oriented outward from the centroid. For partial scans, we compute 33-D FPFH descriptors~\cite{rusu2009fpfh} for both query normal signs, using radius $5v$. For each template and sign, we retrieve the top-3 matches per query keypoint by matrix multiplication.

\paragraph{Pose hypotheses.}
We sample 4,096 sets of three correspondences per template and normal sign, reject triangles with edge-length ratios below 0.85, and estimate rigid transformations using batched Kabsch SVD. We rank the poses by a smooth truncated inlier count within $2v$. The three highest-ranked poses per sign, the identity, and the eight best rotations from the 24-element octahedral group form the candidate set.

\paragraph{Pose refinement.}
For partial scans, we refine the candidates using one-sided trimmed ICP from query to reference, avoiding a penalty for unobserved reference regions. We use 16 point-to-point and 16 point-to-plane iterations with 78\% of correspondences retained. The coarse residual is $L_k = 0.5\,q_{50}(d) + 0.5\,q_{75}(d)$. Templates within 1.25 times the best residual receive a 4,096-point point-to-plane refinement (15 iterations, 82\% trim). For small size variations, we optionally perform three Umeyama isotropic scale updates, each interleaved with four point-to-plane iterations, with scale constrained to $[0.95, 1.05]$.

\subsection{Local Geometric Reference Field}
Given query $Q$ aligned to template $T_k$ via $(s_k, \mathbf{R}_k, \mathbf{t}_k)$, let $\mathbf{p}'_i = s_k \mathbf{R}_k \mathbf{p}_i + \mathbf{t}_k$ and $\mathbf{n}'_i = \mathbf{R}_k \mathbf{n}_i$ denote the transformed point and normal, and let $h_{ik} = \max(h_k, s_k h_Q)$ be the pair spacing scale. Retrieving the 8 nearest template points $\mathcal{N}_8^{T_k}(\mathbf{p}'_i)$, we decompose the local geometric residual into three dimensionless geometric quantities:
\begin{align}
  \tilde{d}_i^{(k)} &= \frac{1}{h_{ik}} \min_{\mathbf{q}_j \in \mathcal{N}_8^{T_k}(\mathbf{p}'_i)} \norm{\mathbf{p}'_i - \mathbf{q}_j}, \label{eq:d_tilde}\\
  \tilde{w}_i^{(k)} &= \frac{1}{h_{ik}} \min_{\mathbf{q}_j \in \mathcal{N}_8^{T_k}(\mathbf{p}'_i)} \left| (\mathbf{p}'_i - \mathbf{q}_j)^{\top}\mathbf{n}_j^{T_k} \right|, \label{eq:w_tilde}\\
  \tilde{\theta}_i^{(k)} &= \frac{1}{\sigma_{\theta,k}} \min_{\mathbf{q}_j \in \mathcal{N}_8^{T_k}(\mathbf{p}'_i)} \sqrt{1 - \left((\mathbf{n}'_i)^{\top}\mathbf{n}_j^{T_k}\right)^2}. \label{eq:theta_tilde}
\end{align}
These terms measure spatial offset, normal displacement from the tangent plane, and sign-invariant normal tilt. The three minima are evaluated independently.

\paragraph{Boundary confidence.}
Near open scan boundaries, one-sided neighborhoods can make PCA normals unreliable. We estimate neighborhood asymmetry from the centroid and radius of each 32-NN neighborhood. The normalized centroid offset is
\begin{equation}
  \beta_i = \frac{\norm{\bar{\mathbf{p}}_{\mathcal{N}_{32}(i)} - \mathbf{p}_i}}{r_{32}(i)},
  \label{eq:beta}
\end{equation}
where $\bar{\mathbf{p}}_{\mathcal{N}_{32}(i)}$ is the neighborhood mean and $r_{32}(i)$ is the 32nd-neighbor distance. An ideal uniform interior disk has zero centroid offset, while a uniform half-disk at a straight open boundary gives the normalized offset
\begin{equation}
  \beta_{\mathrm{edge}} = \frac{4}{3\pi} \approx 0.4244.
  \label{eq:beta_edge}
\end{equation}
Using this geometric constant and a chosen fourth-power decay, we define a smooth interior confidence $w_{\mathrm{int},i} = \exp\bigl(-(\beta_i / \beta_{\mathrm{edge}})^4\bigr)$ and a 1-ring dilated halo weight $w_{\mathrm{obj},i} = \exp\bigl(-(\beta_i^{\mathrm{dil}} / \beta_{\mathrm{edge}})^4\bigr)$ using $\beta_i^{\mathrm{dil}} = \max\bigl(\beta_i,\; q_{0.75}(\{\beta_m\}_{m\in\mathcal{N}_{16}(i)})\bigr)$. The resulting geometric reference energy is
\begin{equation}
  E_i^{(k)} = \sqrt{\bigl(\tilde{d}_i^{(k)}\bigr)^2 + \bigl(\tilde{w}_i^{(k)}\bigr)^2 + \bigl(w_{\mathrm{int},i}\,\tilde{\theta}_i^{(k)}\bigr)^2}.
  \label{eq:energy}
\end{equation}

\subsection{Reference Envelope and Anomaly Scoring}
We evaluate each aligned reference independently rather than merging point clouds, which can create duplicate surfaces under small alignment or shape differences. We retain the refined template index set $\mathcal{K}_{\mathrm{valid}} = \{k : L_k^{\mathrm{sim}} \le 1.18 \min_m L_m^{\mathrm{sim}}\}$:
\begin{equation}
  E_{\mathrm{env}}(\mathbf{p}_i) = \min_{k \in \mathcal{K}_{\mathrm{valid}}} E_i^{(k)}.
  \label{eq:envelope}
\end{equation}
A low envelope score indicates that at least one reference explains the query point well. The minimum can also suppress defects that resemble normal template variations.

To reduce isolated noise and account for scan-dependent residual scales, we compute a 16-NN smoothed energy $\bar{E}_i = 0.5\,E_{\mathrm{env}}(\mathbf{p}_i) + 0.5\,\mathrm{mean}_{m\in\mathcal{N}_{16}(i)} E_{\mathrm{env}}(\mathbf{p}_m)$, apply per-object robust SNR normalization with interior gating,
\begin{equation}
  z_i = w_{\mathrm{obj},i} \cdot \frac{\max(\bar{E}_i - \mathrm{med}(\bar{E}),\; 0)}{\max(\mathrm{IQR}(\bar{E}),\; 0.35)},
  \label{eq:snr}
\end{equation}
and average scores at two neighborhood scales: $S(\mathbf{p}_i) = 0.5\,\bar{z}_{64}(\mathbf{p}_i) + 0.5\,\bar{z}_{128}(\mathbf{p}_i)$, where $\bar{z}_M$ averages $z$ over the $M$ nearest query neighbors. The object-level anomaly score is $S_{\mathrm{obj}}(Q) = \max_i S(\mathbf{p}_i)$, and full-resolution point scores (when $|Q| > N_{\max}$) are recovered via exact GPU 1-NN transfer.

\section{Experiments}
\label{sec:exp}

\subsection{Datasets, Metrics, and Protocol}
Real3D-AD~\cite{liu2023real3dad} includes 12 real-world categories with partial laser scans and full-view normal references. Anomaly-ShapeNet~\cite{li2024shapenet} includes 40 categories with complete CAD point clouds. We use four normal references per category unless otherwise noted. We report AUROC and average precision (AP) at both object (O-) and point (P-) levels. Point scores are transferred to the original resolution (Sec.~\ref{sec:method}). All experiments run on a single NVIDIA RTX 5060 Ti (16~GB), without training or external pretraining.

\subsection{Main Results on Real3D-AD and Anomaly-ShapeNet}

\begin{table*}[!t]
\centering
\caption{Comparison on Real3D-AD and Anomaly-ShapeNet. AUROC (\%), reported by each method; protocols and supervision may differ. Best in bold, second best underlined; dash: unreported in cited sources. Baseline results include published comparisons~\cite{ismp2025,grim2026}.}
\label{tab:main}
\footnotesize
\setlength{\tabcolsep}{5.5pt}
\begin{tabular}{@{}lllcccc@{}}
\toprule
& & & \multicolumn{2}{c}{\textbf{Real3D-AD (12 classes)}} & \multicolumn{2}{c}{\textbf{Anomaly-ShapeNet (40 classes)}} \\
\cmidrule(lr){4-5}\cmidrule(lr){6-7}
\textbf{Method} & \textbf{Venue} & \textbf{Paradigm / Training} & \textbf{O-AUROC} & \textbf{P-AUROC} & \textbf{O-AUROC} & \textbf{P-AUROC} \\
\midrule
BTF (FPFH)~\cite{horwitz2023btf} & CVPRW'23 & Training-free (FPFH) & 60.3 & 73.3 & 52.8 & 62.8 \\
PatchCore (FPFH)~\cite{roth2022patchcore} & CVPR'22 & Training-free (FPFH) & 59.3 & 68.2 & 56.8 & 58.0 \\
Reg3D-AD~\cite{liu2023real3dad} & NeurIPS'23 & Training-free (PointMAE) & 70.4 & 70.5 & 57.2 & 66.8 \\
IMRNet~\cite{li2024shapenet} & CVPR'24 & Trained reconstruction & 72.5 & -- & 66.1 & 65.0 \\
R3D-AD~\cite{zhou2024r3dad} & ECCV'24 & Diffusion & 73.4 & -- & 74.9 & -- \\
ISMP~\cite{ismp2025} & AAAI'25 & Training-free (pretrained) & 76.7 & 83.6 & -- & 69.1 \\
PO3AD~\cite{ye2025po3ad} & CVPR'25 & Synthetic offset training & 76.5 & 65.0 & 83.9 & 89.8 \\
PASDF~\cite{li2025pasdf} & ICCV'25 & Neural SDF & 80.2 & 74.5 & 90.0 & 89.7 \\
Template3D-AD~\cite{template3dad2025} & IJCAI'25 & Training-free (PointMAE+FPFH) & 84.4 & -- & 86.5 & -- \\
MC3D-AD~\cite{grim2026} & IJCAI'25 & Unified reconstruction & 78.2 & 76.8 & 84.2 & 75.9 \\
Reg2Inv~\cite{grim2026} & NeurIPS'25 & Trained registration+memory & 78.0 & 87.8 & 86.1 & 88.2 \\
AARD~\cite{wu2026aard} & CVPR'26 & Trained reconstruction & 82.0 & 86.0 & 93.0 & -- \\
GRIM~\cite{grim2026} & NeurIPS'26 & Synthetic supervision & 87.2 & 91.3 & \textbf{97.4} & 94.5 \\
\midrule
\rowcolor{phystint}
\textbf{TanField (Rigid EnvMS)} & Ours & Learning-free (geometry) & \underline{91.25} & \underline{97.18} & 93.94 & \textbf{98.43} \\
\rowcolor{phystint}
\textbf{TanField (SimEnvMS)} & Ours & Learning-free (geometry) & \textbf{91.60} & \textbf{97.20} & \underline{94.05} & \underline{98.42} \\
\bottomrule
\end{tabular}
\end{table*}

\paragraph{Real3D-AD.}
As shown in Table~\ref{tab:main}, TanField (SimEnvMS) achieves 91.60\% O-AUROC, 90.17\% O-AP, 97.20\% P-AUROC and 66.80\% P-AP. Relative to GRIM~\cite{grim2026}, the AUROC gains are 4.40 and 5.90 percentage points.

Table~\ref{tab:real3d_percls} shows the category-level results. Three categories reach 100\% O-AUROC (candybar, fish and seahorse). The independent reference envelope improves detection in several categories, notably chicken (76.14\% to 89.71\%) and diamond (89.72\% to 98.20\%). The rigid configuration also achieves 91.25\% O-AUROC and 97.18\% P-AUROC.

\paragraph{Anomaly-ShapeNet.}
TanField obtains 94.05\% O-AUROC, 96.93\% O-AP, 98.42\% P-AUROC and 87.00\% P-AP. GRIM~\cite{grim2026} reports higher object-level AUROC, while TanField achieves higher point-level AUROC. The results indicate strong geometric localization without learned representations. Cross-paper differences in supervision and evaluation preclude a claim of uniform superiority.

\begin{table}[!t]
\centering
\caption{Per-class Real3D-AD results. O and P denote object- and point-level AUROC (\%). Best values per metric and category in bold.}
\label{tab:real3d_percls}
\scriptsize
\setlength{\tabcolsep}{3.4pt}
\begin{tabular}{@{}lcccccc@{}}
\toprule
& \multicolumn{2}{c}{\textbf{Single (v3\_BndMax)}} & \multicolumn{2}{c}{\textbf{Rigid (EnvMS)}} & \multicolumn{2}{c}{\textbf{Full (SimEnvMS)}} \\
\cmidrule(lr){2-3}\cmidrule(lr){4-5}\cmidrule(lr){6-7}
\textbf{Category} & \textbf{O} & \textbf{P} & \textbf{O} & \textbf{P} & \textbf{O} & \textbf{P} \\
\midrule
airplane & \textbf{77.44} & \textbf{94.05} & 76.32 & 93.82 & 77.28 & 93.49 \\
candybar & 98.96 & 97.08 & \textbf{100.00} & 99.23 & \textbf{100.00} & \textbf{99.29} \\
car & 89.08 & 95.32 & 92.44 & 97.97 & \textbf{93.24} & \textbf{98.03} \\
chicken & 76.14 & 93.15 & \textbf{89.74} & 93.07 & 89.71 & \textbf{93.27} \\
diamond & 89.72 & 97.36 & 98.04 & 98.82 & \textbf{98.20} & \textbf{98.87} \\
duck & \textbf{86.72} & 96.58 & 85.04 & 98.21 & 86.68 & \textbf{98.37} \\
fish & 99.96 & 97.05 & \textbf{100.00} & \textbf{99.57} & \textbf{100.00} & \textbf{99.57} \\
gemstone & 81.80 & 93.90 & 82.44 & 96.44 & \textbf{82.48} & \textbf{96.48} \\
seahorse & 99.04 & 95.39 & \textbf{100.00} & \textbf{98.49} & \textbf{100.00} & 98.48 \\
shell & 74.96 & 89.51 & 78.61 & 92.42 & \textbf{78.85} & \textbf{92.43} \\
starfish & 96.60 & 96.89 & 98.48 & \textbf{99.06} & \textbf{98.56} & \textbf{99.06} \\
toffees & 87.68 & 96.48 & 93.92 & 99.06 & \textbf{94.24} & \textbf{99.07} \\
\midrule
\rowcolor{phystint}
\textbf{Mean (12 cls)} & 88.17 & 95.23 & 91.25 & 97.18 & \textbf{91.60} & \textbf{97.20} \\
\bottomrule
\end{tabular}
\end{table}

\begin{table}[!t]
\centering
\caption{Component ablation and few-shot scaling. Real3D-AD (12 classes). Best results within each experiment group in bold.}
\label{tab:ablation}
\scriptsize
\setlength{\tabcolsep}{4pt}
\begin{tabular}{@{}lcccc@{}}
\toprule
\textbf{Configuration} & \textbf{O-AUC} & \textbf{O-AP} & \textbf{P-AUC} & \textbf{P-AP} \\
\midrule
A1: Euclidean offset & 80.0 & 78.9 & 89.8 & 44.4 \\
A2: + Tangent-plane deflection & 82.6 & 81.1 & 91.1 & 47.2 \\
A3: + Intrinsic normal tilt & 86.0 & 83.9 & 94.8 & 56.1 \\
A5: + Multi-scale SNR (no gate) & 86.6 & 84.9 & 96.3 & 61.0 \\
A4: + Half-disk boundary gate & 88.1 & 86.6 & 96.2 & 61.8 \\
A6: + Rigid reference envelope & 91.3 & 90.1 & 97.2 & 66.4 \\
\rowcolor{phystint}
\textbf{A7: + Bounded scale (full)} & \textbf{91.6} & \textbf{90.2} & \textbf{97.2} & \textbf{66.8} \\
\midrule
1-shot ($K=1$) & 79.8 & 78.2 & 92.9 & 47.2 \\
2-shot ($K=2$) & 88.9 & 87.0 & 95.7 & 59.8 \\
3-shot ($K=3$) & 90.9 & 89.7 & 96.9 & 66.1 \\
\rowcolor{phystint}
\textbf{4-shot ($K=4$, full)} & \textbf{91.6} & \textbf{90.2} & \textbf{97.2} & \textbf{66.8} \\
\bottomrule
\end{tabular}
\end{table}

\subsection{Component Ablation and Few-Shot Scaling}
\begin{figure*}[!t]
  \centering
  \includegraphics[width=\textwidth]{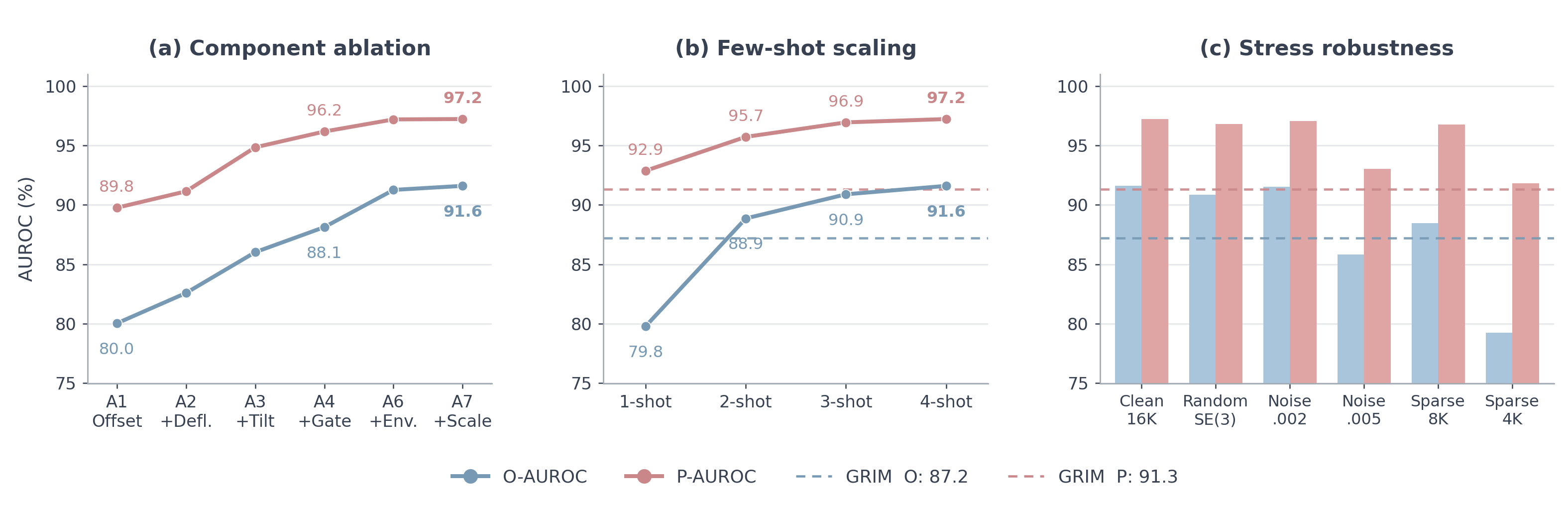}
  \caption{Component ablation, few-shot scaling, and stress robustness on Real3D-AD (12 classes). (a) Selected ablation stages improve O-AUROC from 80.04\% to 91.60\%. (b) With two templates, TanField reaches 88.86\% O-AUROC and 95.72\% P-AUROC. (c) Robustness to random rigid transformations, measurement noise, and point sparsity. Dashed lines indicate the reported GRIM results. The AUROC axis starts at 75\%.}
  \label{fig:analysis}
\end{figure*}

Table~\ref{tab:ablation} and Figure~\ref{fig:analysis}(a)--(b) report component ablations and the effect of reference count on Real3D-AD. All changes below are in percentage points.

\paragraph{Local geometric field (A1--A3).}
Adding tangent-plane deflection increases O-AUROC from 80.04 to 82.59. Including normal tilt further raises O-AUROC to 86.02 and P-AP from 47.17 to 56.07. These results support the use of local surface orientation in addition to spatial displacement.

\paragraph{Calibration and boundary confidence (A3, A5, A4).}
Multi-scale SNR improves P-AP to 60.98 without the boundary gate. Adding the gate raises O-AUROC by 1.51 and P-AP by 0.79, while P-AUROC decreases slightly (96.29 to 96.17).

\paragraph{Reference envelope (A4--A6).}
Independent multi-template scoring improves O-AUROC by 3.13 and P-AP by 4.64, consistent with better handling of normal shape variation.

\paragraph{Bounded scale (A6--A7).}
Scale refinement provides a smaller gain of 0.34 O-AUROC and 0.42 P-AP.

\paragraph{Reference count.}
From one to four templates, O-AUROC rises from 79.79 to 91.60 and P-AUROC from 92.87 to 97.22. The largest gains occur from one to two references, with diminishing returns thereafter.

\subsection{Robustness and Computational Efficiency}
Table~\ref{tab:robust} summarizes robustness and efficiency on Real3D-AD.

\paragraph{Pose robustness.}
Random rotations and translations yield 90.85\% O-AUROC and 96.82\% P-AUROC, compared with 91.61\% and 97.20\% on unperturbed scans.

\paragraph{Measurement noise.}
Mild Gaussian noise ($\sigma = 0.002$) has little impact, whereas larger perturbations degrade performance. At $\sigma = 0.005$ and $0.010$, O-AUROC falls to 85.84\% and 73.69\%, respectively.

\paragraph{Sampling density.}
At 8,192 points, P-AUROC remains 96.77\%, but O-AUROC drops to 88.45\%. Further subsampling causes larger losses.

\paragraph{Computational efficiency.}
At 16,384 points, inference takes 1017.8~ms/object (0.98~FPS), with 0.19~s/class setup and 1.92~GB peak VRAM. At 8,192 points, latency decreases to 822.3~ms (1.22~FPS), at the cost of detection accuracy.

\begin{table}[!t]
\centering
\caption{Robustness and deployment efficiency. Real3D-AD, SimEnvMS. Setup: 0.19~s/class; peak VRAM: 1.92~GB; no training.}
\label{tab:robust}
\scriptsize
\setlength{\tabcolsep}{3.8pt}
\begin{tabular}{@{}lccccc@{}}
\toprule
\textbf{Condition} & \textbf{O-AUC} & \textbf{P-AUC} & \textbf{P-AP} & \textbf{ms/obj} & \textbf{FPS} \\
\midrule
\rowcolor{phystint}
Clean ($N = 16,384$) & \textbf{91.6} & \textbf{97.2} & 66.7 & 1017.8 & 0.98 \\
Random $SE(3)$ & 90.9 & 96.8 & 63.6 & -- & -- \\
Noise $\sigma = 0.002$ & 91.5 & 97.1 & \textbf{66.9} & -- & -- \\
Noise $\sigma = 0.005$ & 85.8 & 93.0 & 57.0 & -- & -- \\
Noise $\sigma = 0.010$ & 73.7 & 82.1 & 28.5 & -- & -- \\
Sparsity $N = 8,192$ & 88.5 & 96.8 & 65.3 & 822.3 & 1.22 \\
Sparsity $N = 4,096$ & 79.3 & 91.8 & 50.3 & 702.7 & 1.42 \\
Sparsity $N = 2,048$ & 66.9 & 86.0 & 33.1 & 597.3 & 1.67 \\
\bottomrule
\end{tabular}
\end{table}

\begin{table}[!t]
\centering
\caption{Object-level readout ablation. Real3D-AD, fixed point scores (97.20\% P-AUROC). $\Delta O$ is the change from P01, in percentage points.}
\label{tab:readout}
\scriptsize
\setlength{\tabcolsep}{3.4pt}
\begin{tabular}{@{}lccc@{}}
\toprule
\textbf{Readout rule} & \textbf{O-AUC} & \textbf{O-AP} & $\Delta O$ \\
\midrule
\rowcolor{phystint}
\textbf{P01: Max (default)} & \textbf{91.60} & 90.17 & 0.00 \\
P12: Strict interior ($0.80\,\beta_{\mathrm{edge}}$) & 91.56 & \textbf{90.18} & $-0.04$ \\
P03: $\sqrt{\mathrm{IQR}}$-scaled max & 91.39 & 89.71 & $-0.21$ \\
P08: $L_{16}$-norm pooling & 91.31 & 89.91 & $-0.29$ \\
P02: Unscaled bgsub max (no IQR) & 91.22 & 89.37 & $-0.38$ \\
P07: $L_{8}$-norm pooling & 90.95 & 89.51 & $-0.65$ \\
P04: Top-1\% mean pooling & 90.47 & 89.04 & $-1.13$ \\
P11: Geometry-gated max $\sqrt{b_{\mathrm{ms}}\,b_{\mathrm{geom}}}$ & 90.20 & 88.60 & $-1.40$ \\
P05 / P06: Top-2\% / 256-pt blob max & 89.78 & 88.41 & $-1.82$ \\
P09: Tail excess mass $\mathrm{relu}(b_{\mathrm{ms}} - 3)$ & 85.71 & 83.53 & $-5.89$ \\
P10: Peak prominence $(m - q_{95}) / (q_{95} - q_{50})$ & 83.56 & 86.82 & $-8.04$ \\
\bottomrule
\end{tabular}
\end{table}

\subsection{Qualitative Results and Object-Level Scoring}
\begin{figure*}[!t]
  \centering
  \includegraphics[width=\textwidth]{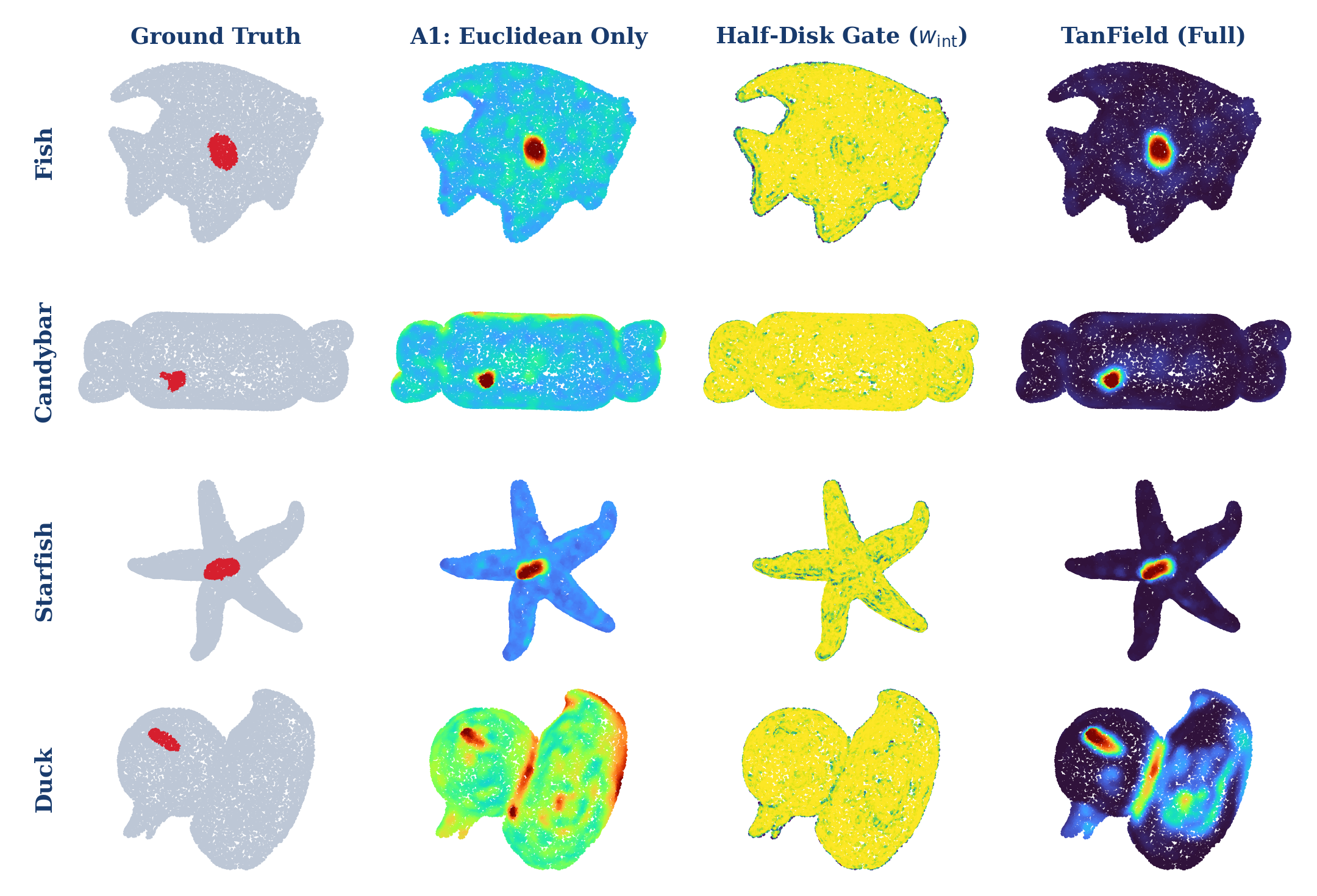}
  \caption{Qualitative point-level localization on Real3D-AD. Compared with Euclidean offset alone (A1), which suffers from severe grazing-edge false positives along the top wrapper of Candybar and the right silhouette of Duck, the analytical half-disk gate ($w_{\mathrm{int}}$, dark along open boundaries) suppresses silhouette artifacts and enables full TanField to isolate each geometric defect with crisp background contrast.}
  \label{fig:qual}
\end{figure*}

Figure~\ref{fig:qual} compares point-level score maps for four Real3D-AD categories. Euclidean offset alone (A1) produces background responses, particularly around the Candybar wrapper and the Duck silhouette. The boundary confidence map highlights open scan boundaries. Full TanField improves defect-to-background contrast, although residual responses remain on Duck. These examples illustrate the combined scoring pipeline.

Table~\ref{tab:readout} compares 12 object-level readout rules on the same point-level anomaly field (97.20\% P-AUROC). Maximum pooling achieves the highest O-AUROC (91.60\%), while strict interior pooling gives a marginally higher O-AP (90.18\% versus 90.17\%). The per-class oracle (92.35\% O-AUROC) requires label-based selection. Alternative pooling rules do not consistently improve object-level detection.

\subsection{Limitations and Scope}
TanField is designed for rigid objects with comparable normal reference surfaces. On MVTec 3D-AD, using only the 3D modality, it achieves 59.13\% I-AUROC and 84.80\% P-AUROC. Large natural shape variations, as observed in organic produce, can violate the rigid or bounded-scale alignment assumption. Defects that change only color or texture cannot be reliably detected from geometry alone. The method also depends on registration quality and local surface estimation. Misalignment may introduce false responses or obscure defects. As shown in Table~\ref{tab:robust}, severe measurement noise and sparse sampling degrade detection performance. Non-rigid reference modeling and complementary appearance information are natural extensions beyond the current scope.

\section{Conclusion}
\label{sec:conclusion}

We presented TanField, a training-free 3D anomaly detector operating directly on normal point clouds without neural networks. Its local geometric reference field combines spatial displacement, tangent-plane deflection, and surface-normal tilt. Boundary confidence attenuates unreliable normal responses, while the pointwise minimum envelope over independent references accommodates normal shape variation. With four normal references per category, TanField achieves 91.60\% and 97.20\% object-level and point-level AUROC on Real3D-AD, and 94.05\% and 98.42\% on Anomaly-ShapeNet, respectively. These results demonstrate the effectiveness of explicit surface geometry for rigid 3D anomaly detection.


\clearpage
\appendix
\section{Complete 40-Class Anomaly-ShapeNet Results}
\label{app:shapenet}

Table~\ref{tab:shapenet_40} reports per-category O-AUROC and P-AUROC for all 40 categories of Anomaly-ShapeNet~\cite{li2024shapenet} under the rigid EnvMS and bounded-scale SimEnvMS configurations. For SimEnvMS, 20 categories have a reported O-AUROC of 100.00\% at the displayed precision. The 40-class means are 94.05\% O-AUROC, 96.93\% O-AP, 98.42\% P-AUROC, and 87.00\% P-AP.

\begin{table*}[!t]
\centering
\caption{Per-category results on Anomaly-ShapeNet. All 40 categories; O and P denote object- and point-level AUROC (\%). Both configurations are learning-free. Best per category and metric in bold.}
\label{tab:shapenet_40}
\footnotesize
\setlength{\tabcolsep}{4.5pt}
\begin{tabular}{@{}lcccc@{\hspace{1.0cm}}lcccc@{}}
\toprule
& \multicolumn{2}{c}{\textbf{Rigid (EnvMS)}} & \multicolumn{2}{c}{\textbf{Full (SimEnvMS)}} & & \multicolumn{2}{c}{\textbf{Rigid (EnvMS)}} & \multicolumn{2}{c}{\textbf{Full (SimEnvMS)}} \\
\cmidrule(lr){2-3}\cmidrule(lr){4-5}\cmidrule(lr){7-8}\cmidrule(lr){9-10}
\textbf{Category} & \textbf{O} & \textbf{P} & \textbf{O} & \textbf{P} & \textbf{Category} & \textbf{O} & \textbf{P} & \textbf{O} & \textbf{P} \\
\midrule
ashtray0 & \textbf{100.00} & 98.73 & \textbf{100.00} & \textbf{98.78} & headset0 & \textbf{100.00} & \textbf{99.42} & \textbf{100.00} & 99.39 \\
bag0 & \textbf{100.00} & \textbf{99.92} & \textbf{100.00} & 99.91 & headset1 & \textbf{100.00} & \textbf{99.83} & \textbf{100.00} & \textbf{99.83} \\
bottle0 & \textbf{100.00} & \textbf{99.91} & \textbf{100.00} & \textbf{99.91} & helmet0 & \textbf{83.77} & 96.53 & 82.03 & \textbf{96.61} \\
bottle1 & \textbf{100.00} & \textbf{99.50} & \textbf{100.00} & 99.41 & helmet1 & \textbf{100.00} & \textbf{99.00} & \textbf{100.00} & 98.99 \\
bottle3 & 97.46 & \textbf{99.17} & \textbf{97.78} & 98.13 & helmet2 & 82.90 & 94.39 & \textbf{84.35} & \textbf{94.92} \\
bowl0 & \textbf{100.00} & \textbf{99.83} & \textbf{100.00} & \textbf{99.83} & helmet3 & 84.85 & 99.62 & \textbf{85.15} & \textbf{99.63} \\
bowl1 & \textbf{96.67} & 98.00 & 95.93 & \textbf{98.18} & jar0 & \textbf{100.00} & \textbf{99.90} & \textbf{100.00} & \textbf{99.90} \\
bowl2 & \textbf{100.00} & \textbf{98.37} & \textbf{100.00} & 98.34 & microphone0 & \textbf{100.00} & \textbf{99.85} & \textbf{100.00} & 99.80 \\
bowl3 & \textbf{100.00} & 99.70 & \textbf{100.00} & \textbf{99.72} & shelf0 & 81.16 & \textbf{96.13} & \textbf{84.93} & 95.87 \\
bowl4 & \textbf{99.26} & 99.61 & \textbf{99.26} & \textbf{99.63} & tap0 & \textbf{89.39} & \textbf{97.64} & 87.58 & 97.56 \\
bowl5 & 88.07 & 99.15 & \textbf{89.47} & \textbf{99.16} & tap1 & \textbf{90.00} & 98.26 & \textbf{90.00} & \textbf{98.34} \\
bucket0 & 98.10 & \textbf{98.42} & \textbf{99.05} & 98.40 & vase0 & \textbf{100.00} & \textbf{99.37} & \textbf{100.00} & 99.34 \\
bucket1 & 87.30 & \textbf{98.23} & \textbf{87.62} & \textbf{98.23} & vase1 & \textbf{100.00} & \textbf{87.06} & \textbf{100.00} & 87.04 \\
cap0 & \textbf{90.37} & \textbf{98.60} & 89.63 & \textbf{98.60} & vase2 & \textbf{100.00} & \textbf{99.94} & \textbf{100.00} & \textbf{99.94} \\
cap3 & 89.47 & 98.66 & \textbf{90.88} & \textbf{98.74} & vase3 & 86.36 & 98.32 & \textbf{86.67} & \textbf{98.40} \\
cap4 & \textbf{87.02} & 98.61 & 86.32 & \textbf{98.66} & vase4 & \textbf{76.67} & 98.20 & 75.76 & \textbf{98.21} \\
cap5 & \textbf{86.67} & 97.50 & 85.96 & \textbf{97.58} & vase5 & \textbf{100.00} & 99.56 & \textbf{100.00} & \textbf{99.57} \\
cup0 & \textbf{100.00} & \textbf{99.80} & \textbf{100.00} & 99.79 & vase7 & \textbf{100.00} & \textbf{99.58} & \textbf{100.00} & 99.51 \\
cup1 & \textbf{100.00} & \textbf{98.97} & \textbf{100.00} & 98.86 & vase8 & 81.52 & \textbf{96.87} & \textbf{83.03} & 96.73 \\
eraser0 & \textbf{100.00} & \textbf{99.91} & \textbf{100.00} & \textbf{99.91} & vase9 & \textbf{80.61} & \textbf{97.30} & \textbf{80.61} & 97.28 \\
\midrule
\rowcolor{phystint}
\multicolumn{6}{@{}l}{\textbf{40-Class Mean (O-AUROC / P-AUROC)}} & 93.94 & \textbf{98.43} & \textbf{94.05} & 98.42 \\
\bottomrule
\end{tabular}
\end{table*}

\end{document}